# Phosphorescent Bellows Actuator for Visibility and State Estimation in Low-Light Environments

Naoto Kikuta[1], Shota Miyake[1*], Takumi Hatano[1], Kazuki Abe[1], Masahiro Watanabe[1], Kenjiro Tadakuma[1*]

[1] Graduate School of Engineering Science, The University of Osaka, Osaka, Japan

*Corresponding author:

Kenjiro Tadakuma

Email: kenjiro.tadakuma@pumech.sys.es.osaka-u.ac.jp

Shota Miyake

Email: shota.miyake@pumech.sys.es.osaka-u.ac.jp

**Abstract**

This paper proposes a passive-luminous soft actuator and a phosphorescent elastomeric material that exhibits luminescence under UV irradiation to enhance the visibility of soft robots in low-light environments. The mechanical and optical properties of this material are evaluated by varying the concentration of phosphorescent powder mixed with silicone rubber. The results reveal a tradeoff, where increasing the powder content improves the initial luminance and afterglow persistence but degrades mechanical properties, such as elongation at break and toughness. Optical characterization indicates that as the concentration increases, the rate of improvement in luminous performance significantly diminishes compared with that in the initial growth phase. Furthermore, we confirm that the phosphorescence phenomenon itself does not significantly affect the mechanical response of the material. Regarding irradiation conditions, sufficient excitation is achieved within approximately 2.0 s, whereas excessive irradiation leads to the re-release of trapped electrons (photo-stimulated detrapping), potentially reducing luminous efficiency. Based on these findings, a bellows-type pneumatic actuator is prototyped with a 10% powder weight ratio to balance flexibility and luminous performance. In dark-room experiments, the actuator length is successfully extracted via image analysis using passive luminescence, enabling internal pressure estimation with high accuracy (RMSE: $8.88 \times 10^{-2}$ kPa). Additionally, we demonstrate that the proposed actuator can be excited and identified by a camera from a distance of 120 m. The proposed method serves as a robust design framework for the remote, non-contact state identification of robots without relying on on-board power or communication systems.

## 1 Introduction

In recent years, the deployment of robots in disaster search and rescue has expanded, enabling

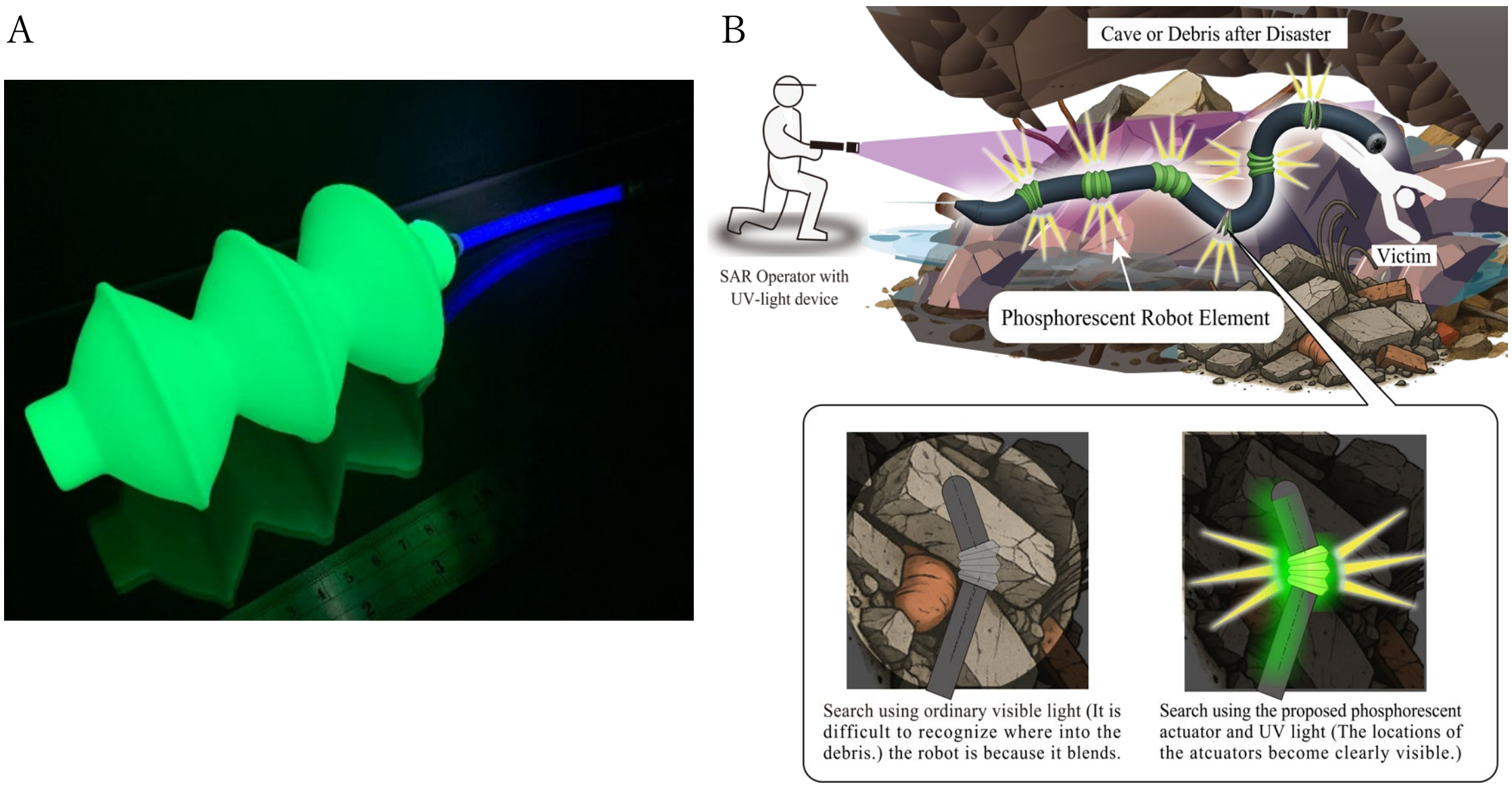

FIG. 1. Concept and application of a passive-luminous soft actuator in disaster scenarios. (A) Prototyped bellow-type pneumatic actuator fabricated from silicone mixed with phosphorescent powder. The material exhibits bright passive luminescence in the dark following external UV excitation. (B) Concept of the proposed method at a disaster site. In low-light environments, such as under rubble, conventional lighting (bottom left) results in blurred boundaries between the robot and debris. In contrast, the proposed method (bottom right) allows for easy identification of the position and posture of the robot via phosphorescent emission. This approach enables remote, non-contact identification without additional on-board batteries or communication equipment

tasks such as victim localization and structural assessment in environments that are challenging or dangerous for humans.[1,2] Robot technology has also enhanced efficiency in debris removal and equipment installation.[3,4] Soft robots are particularly promising for such applications based on their ability to navigate confined spaces via shape deformation.[5,6]

To facilitate operations in low-light disaster scenarios, addressing visibility through self-emission is highly effective.[7,8] Integrating luminous functions into actuators allows operators to track a robot’s movement visually, enhancing both safety and operational efficiency.[9] Such illumination also prevents multi-robot collisions and fosters smoother human–robot collaboration.

However, integrating light-emitting components typically requires large batteries, which compromise the flexibility and lightweight nature of soft robots. Furthermore, the energy consumed by active illumination is a drawback for long-term operations.[10] To address these issues, passive luminescence has been considered as an effective alternative,[7] enhancing visibility without the weight penalties of battery-powered systems. Although bioluminescence and fluorescence have been reported in microrobotics,[11,12] no studies have clarified the relationship between passive luminous additives and the mechanical properties of macro-scale soft actuators for practical disaster response. Additionally, an actuator capable of maintaining practical output has yet to be realized.

In this study, we evaluated phosphorescent soft materials and developed a passive-luminous soft actuator (see Fig. 1(A)). By analyzing silicone mixed with phosphorescent powder, we investigated variations in mechanical and luminous performance relative to powder content to identify the optimal mixing ratio in terms of flexibility and strength. Furthermore, we fabricated a bellows-structured pneumatic actuator and determined that its length and internal pressure can be estimated based on passive luminescence. The proposed system significantly enhances visibility in disaster sites, where external lighting and communication are limited (see Fig. 1(B)). The developed actuator spontaneously emits light, even after external sources are removed, enabling the non-contact identification of the robot’s state without additional internal energy sources.

# 2 Material Evaluation

## 2.1 Principles of Fluorescence and Phosphorescence and Proposal of Materials

### 2.1.1 Mechanism of Fluorescence and Phosphorescence via UV Irradiation

Passive luminescence involves the absorption and re-emission of external energy, such as invisible UV radiation (<400 nm), as visible light.[13–15] This category includes fluorescence and phosphorescence, which are distinguished by their decay dynamics. In fluorescence, electrons return to their ground state almost instantaneously after excitation, causing emission to cease immediately upon light source removal. Conversely, phosphorescence involves transitions to higher energy orbits, followed by a gradual return to lower orbits. This delayed process enables persistent emission ranging from minutes to hours, ensuring long-term visibility in dark environments, even after excitation sources are removed.

### 2.1.2 Soft Materials with Fluorescent and Phosphorescent Properties

The proposed actuator must balance mechanical flexibility with high initial luminance and persistent afterglow to ensure visibility in dark environments. Therefore, we developed a material composition integrating passive light storage via UV irradiation with the robust physical properties required for soft robotic systems.

Ecoflex 00-30 (Smooth-On, Inc., USA) was selected as the actuator base for its high flexibility, large tensile elongation, and transparency, which enables efficient visible light emission.[13] This material’s high elasticity after curing allows it to withstand significant pneumatic deformations, making it an ideal matrix for soft actuators. For the luminous component, we utilized Luminova® G-300M (Nemoto & Co., Ltd., Japan), which is a strontium aluminate (($\mathrm{SrAl_2O_4}$) phosphor activated with $\mathrm{Eu^{2+}}$ and $\mathrm{Dy^{3+}}$.[16] Luminova features high excitation efficiency under short-duration UV irradiation, persistent afterglow for several hours, and excellent chemical stability, ensuring no degradation in luminous performance when mixed with silicone.[15,16]

While the apparent size of slightly agglomerated secondary particles reaches approximately 80 µm, Luminova G-300M features a representative particle size of 25 µm with a deviation of ±4 µm and a maximum size of 60 µm, as determined by laser diffraction. This size range ensures uniform dispersion within the silicone matrix.[17] The powder emits in the green spectrum (520–530 nm), providing high visibility in dark environments.[16,18]

## 2.2 Research Objectives

Because increasing additives to enhance luminous performance typically degrades transparency and mechanical properties,[19] determining the optimal mixing ratio is crucial. We evaluated the tradeoff between luminous characteristics and mechanical properties to identify the ideal composition for phosphorescent soft actuators.

## 2.3 Test Specimens

Dumbbell-shaped specimens (JIS K 6251 Type 3) were fabricated with Luminova powder contents of 0, 1, 2, 3, 4, 5, 10, 20, and 30 g per 50 g of Ecoflex 00-30.[20] To ensure uniform dispersion and prevent sedimentation, which are challenges identified with magnetic stirrers due to high material viscosity and powder density, manual stirring was performed for 5 min. Following vacuum degassing, the mixture was cast and cured in stages (25 °C for 4 h, 80 °C for 2 h, and 100 °C for 1 h) to maximize mechanical strength. For optical evaluation, rectangular specimens (30 × 30 × 3 mm) were prepared using the same mixing ratios to ensure uniform UV irradiation.

## 2.4 Mechanical Property Evaluation

Tensile tests were conducted to evaluate the effects of powder content and phosphorescent state on the silicone’s mechanical properties. Using a universal testing machine (TENSILON STB-1225S, A&D Co., Ltd.) at a speed of 400 mm/min, specimens were measured in both non-phosphorescent and UV-excited states (see Figs. 2(A) and 2(B)). Evaluation metrics, calculated from the average of three measurements per condition, included ultimate tensile strength, toughness (calculated as area under the stress–strain curve), and Young’s modulus. Young’s modulus was derived from the initial slope of the stress–stroke curve between 0 and 20 mm.

Figures 2(C) and (D) present representative stress–stroke curves for the non-phosphorescent and phosphorescent states, respectively. Figures 2(E) and (F) present the mean and standard deviation of the ultimate tensile strength and toughness, respectively, for both states, calculated from three trials per powder content. As powder content increases, the Young’s modulus rises while the stroke at break decreases. While no clear trend in strength or toughness can be observed up to 5 g, a general downward trend emerges between 5 and 30 g. The exceptional result at 10 g (phosphorescent), which is comparable with the 3-g non-phosphorescent state, is likely attributable to manufacturing variations. The observed mechanical changes result from the rigid powder acting as a filler that constrains the elastomer matrix’s deformation, thereby increasing the overall elastic modulus.[21] Simultaneously, these rigid particles interpose between flexible elastomer chains, disrupting matrix continuity and causing local stress concentrations, acting as undeformable fixed points and leading to premature fracture.[17,22] As powder content increases, reduced inter-particle distance facilitates agglomeration and interfacial debonding,[21,23] further intensifying stress concentration. Given the powder’s large particle size relative to typical fillers, increasing content creates coarse mechanical discontinuities, triggering a chain reaction of localized fractures, even with uniform dispersion.[22,24]

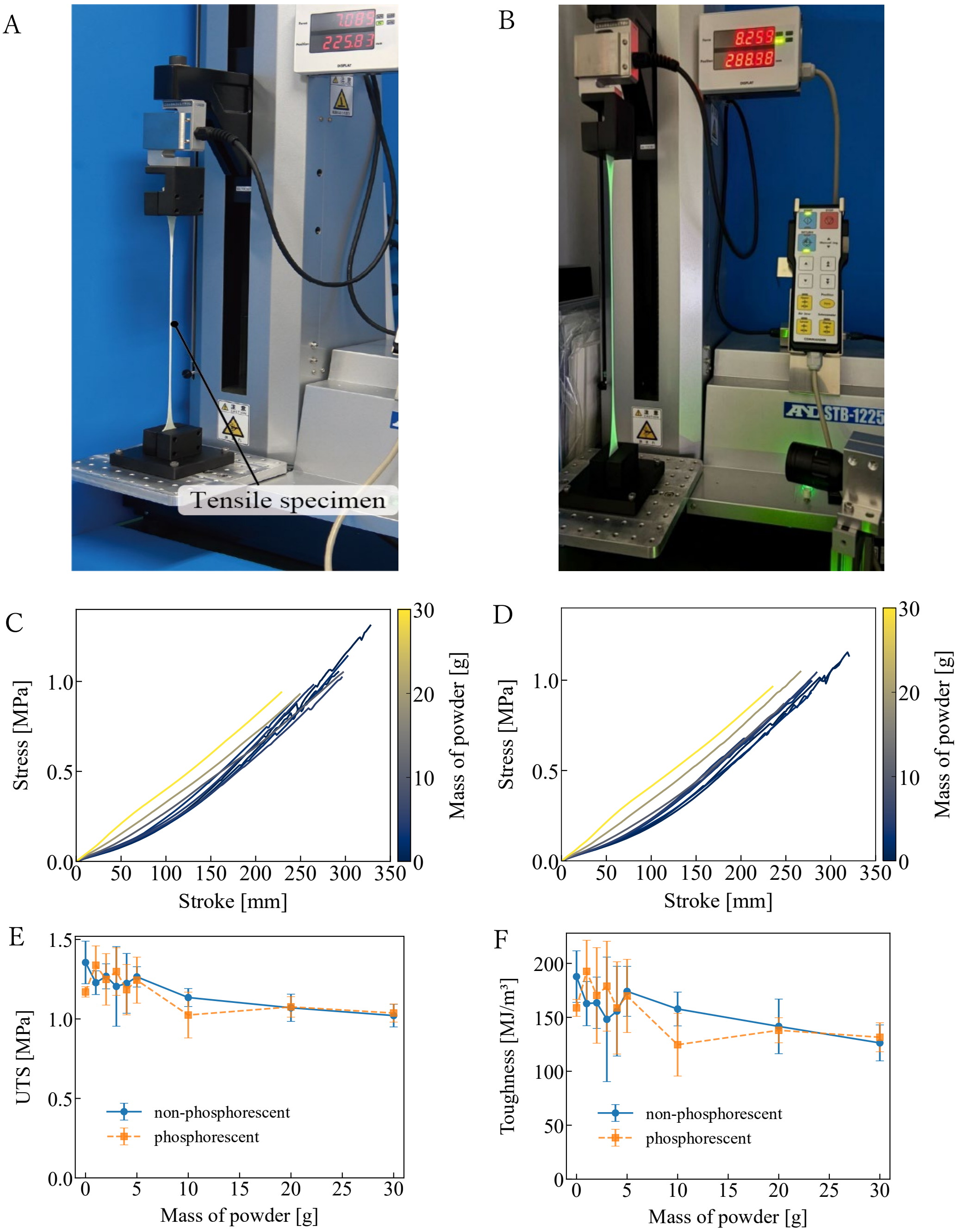

FIG. 2. Effects of phosphorescent powder content and excitation state on mechanical properties of silicone material. (A, B) Tensile testing using a tabletop universal testing machine. Tests were conducted at a tensile speed of 400 mm/min at room temperature. (A) shows a non-luminous state under normal lighting, and (B) shows a passive-luminous state immediately after UV irradiation. (C, D) Representative stress–stroke curves for various powder contents (0–30 g). In both (C) non-luminous and (D) luminous states, Young's modulus increases, and the stroke at failure decreases as powder content increases. (E, F) Changes in mechanical properties relative to powder weight (mean ± SD, n=3). (E) shows ultimate tensile strength (UTS), and (F) shows toughness. Data for non-luminous (blue) and luminous (orange) states largely overlap for all indices, indicating that the phosphorescence phenomenon does not alter the deformation behavior of the material. Conversely, for conditions exceeding 5 g of powder, the strength tends to decrease due to stress concentration caused by filler particles.

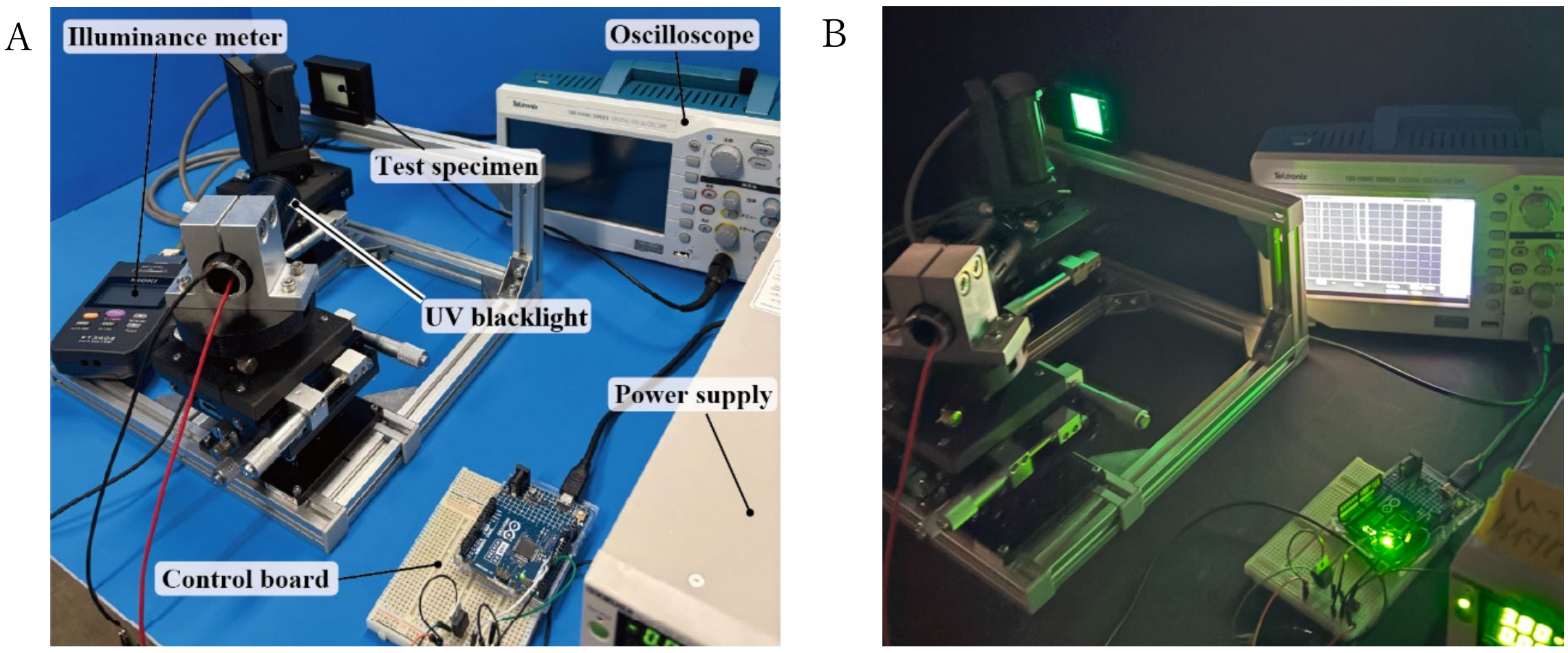

FIG. 3. Experimental setup and measurement procedure for optical characterization. (A) Configuration of experimental setup for measuring passive-luminous characteristics. The system consists of a UV blacklight (wavelength: 365 nm), specimen, digital illuminance meter, and microcontroller board (Arduino) to control the irradiation duration. The output from the illuminance meter is recorded via an oscilloscope. (B) Measurement procedure in dark conditions. Minute changes in luminous intensity after turning off the blacklight are captured with a resolution of 0.1 lx using a high-precision illuminance meter compliant with Japanese Industrial Standards (JIS C 1609-1 Class AA). The setup was shielded from stray light (e.g., from the oscilloscope and microcontroller) to ensure measurement accuracy.

No significant differences in mechanical properties can be observed between the phosphorescent and non-phosphorescent states because the phosphorescence phenomenon is a light storage and release process that does not involve thermal energy,[15,25,26] causing almost no temperature rise or chemical change in the material during UV excitation. These findings clarify that although the phosphorescence phenomenon itself does not affect the mechanical response, increased powder content raises the Young’s modulus and reduces both extensibility and toughness. This pattern indicates a functional limit to the powder content depending on the mechanical requirements of the soft robot.

## 2.5 Optical Property Evaluation

To evaluate the luminous characteristics of the phosphorescent soft material, we investigated the effects of powder content and UV irradiation time on luminous intensity.

The experimental setup (see Figs. 3(A) and 3(B)) included a UV blacklight (MR-UV, Alfa Mirage Co., Ltd.; wavelength: 365 nm; rated optical output: 1000 mW) and digital illuminance meter (FT3424, Hioki E.E. Corporation; accuracy: ±2%; resolution: 0.01 lx; sampling interval: 0.5 s). The specimens were irradiated at a 30° angle relative to the surface normal from a 210 mm distance, while the illuminance meter was positioned 40 mm away at a 40° receiving angle, also relative to the surface normal. A stabilized 3.8 V power supply and an Arduino were used to control irradiation time. Illuminance data were recorded in real-time using an oscilloscope in the 200 lx range (0.1 lx resolution), complying with JIS C 1609-1 Class AA and DIN 5032-7 Class B standards.

### 2.5.1 Effects of Phosphorescent Powder Content on Luminous Intensity

We investigated the temporal changes in illuminance for powder contents of 0, 1, 2, 3, 4, 5, 10, 20, and 30 g (per 50 g of Ecoflex) following one minute of UV irradiation. To convert recorded voltages into illuminance, the voltage from the 0-g specimen was subtracted as a baseline. After one minute of irradiation, the energy levels within the phosphor (both shallow and deep traps) reach a sufficiently saturated state.[27] Consequently, the decay behavior can be accurately approximated by the following single-exponential model without considering multi-stage decay:

$$I(t) = Ae^{-\frac{t}{\tau}}, \tag{1}$$

where $I(t)$ is the brightness at time $t$ after excitation ends, $A$ is the initial brightness, and $\tau$ is the time constant representing the duration required to reach a fraction $1 / e$ of the initial value. The offset component $C$ was fixed at zero for this analysis.

This model enables the direct comparison of decay constants $\tau$ across concentrations by excluding excessive degrees of freedom. Figure 4(A) presents the decay curves and fitting results in a semi-logarithmic plot. While initial illuminance increases monotonically up to 20 g and saturates toward 30 g, the improvement in $\tau$ varies with concentration. To analyze this relationship, we defined the increment in $\tau$ per 1 g of powder as the “phosphorescence intensity change rate.” In the low-concentration range (1–5 g), $\tau$ increases from 1.1 to 2.4 s, despite temporary decreases at 3 and 4 g. The average phosphorescence intensity change rate in this interval is 0.325 s/g. The 5–10 g range exhibits a similar rate of 0.340 s/g ($\tau$ = 4.1 s). Conversely, in the high-concentration range (10–30 g), although a plateau occurs at 20 g, the average phosphorescence intensity change rate drops to 0.110 s/g or approximately one-third of the efficiency in the 5–10 g range. These results confirm that phosphorescent performance gains diminish and approach saturation beyond 10 g.

### 2.5.2 Evaluation of Irradiation Time Dependency

Recognizing the tradeoff between mechanical and phosphorescent performance, we evaluated the continuity of passive luminescence relative to irradiation time for specimens ranging from 3 g (which does not affect mechanical properties) to 20 g (where mechanical properties are approximately 75% of those without additives). Specifically, for four types of specimens with powder contents of 3, 5, 10, and 20 g, we measured the temporal changes in illuminance while varying the irradiation time between 0.5, 1.0, 2.0, 3.0, 4.0, 5.0, 10.0, 30.0, and 60.0 s. Based on the obtained data, we discuss the excitation states of the phosphorescent powder and saturation characteristics of passive luminescence relative to irradiation time.

The decay characteristics of illuminance involve changes in the excitation state based on the irradiation time. Through this process, the fast and slow decay components are thought to be separated clearly.[15,25] Accordingly, for the evaluation of time dependency, parameter identification was performed using the following double-exponential model:

$$I(t) = A_1 e^{-\frac{t}{\tau_1}} + A_2 e^{-\frac{t}{\tau_2}} + C, \tag{2}$$

where $A_1$, $A_2$ and $\tau_1$, $\tau_2$ represent the amplitudes and time constants of each decay component,

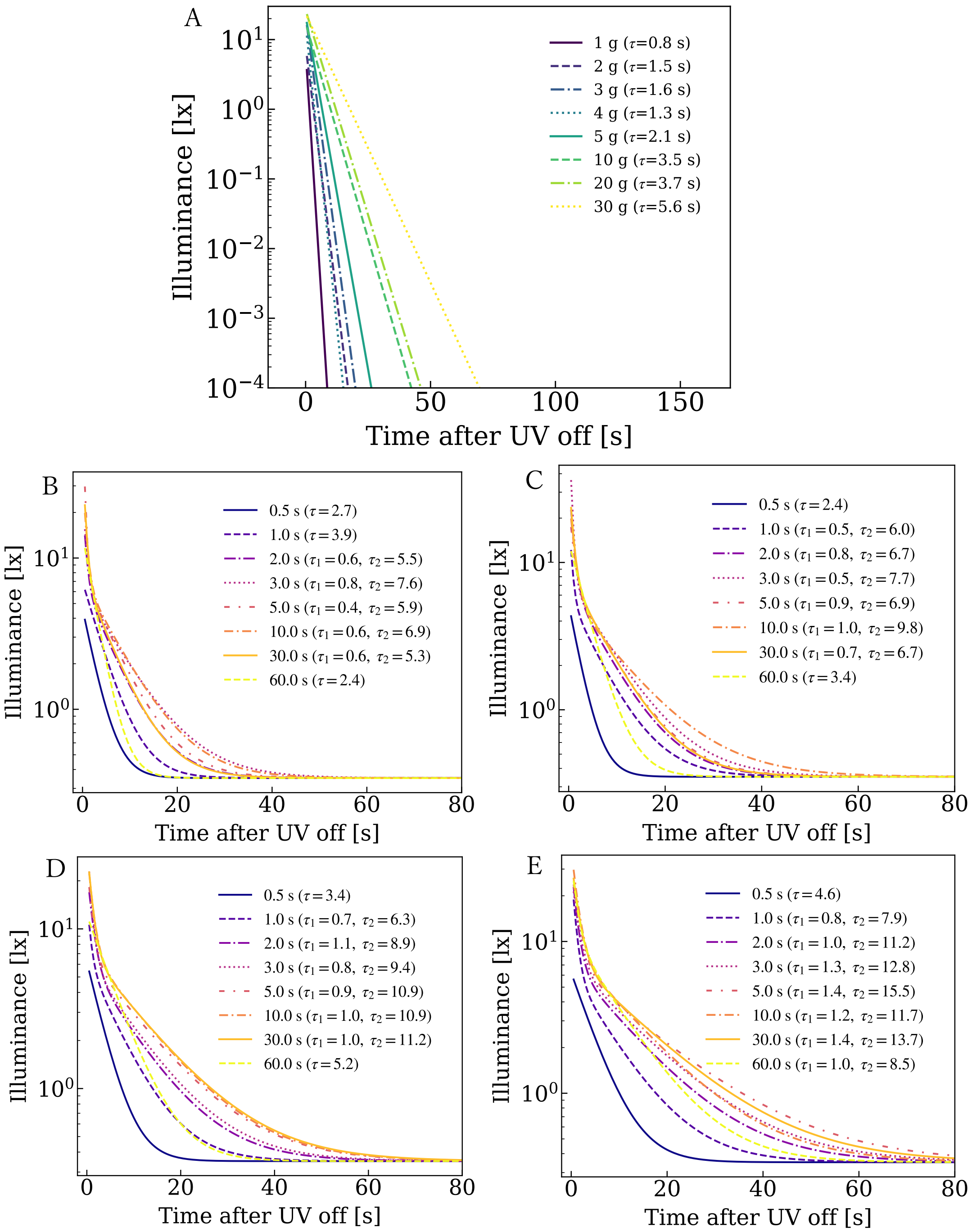

FIG. 4. Evaluation of luminous decay characteristics and irradiation time dependency of phosphorescent silicone. (A) Changes in luminous intensity relative to phosphorescent powder content (1–30 g). Decay after 1.0 min of UV irradiation is approximated using a single-exponential model. While initial illuminance and the time constant $\tau$ improve with increasing powder content, the improvement efficiency per unit mass decreases in high-concentration regions (above 10 g), showing a saturation tendency. (B–E) Dependency on irradiation duration (0.5–60.0 s) for each powder content: (B) 3 g, (C) 5 g, (D) 10 g, and (E) 20 g. In all conditions, afterglow persistence improves significantly with irradiation of 2.0 s or longer. Conversely, excessive irradiation of 30.0 s or more reduces luminous efficiency via photo-stimulated detrapping or results in only marginal improvements.

respectively, and $C$ is a constant term. This evaluation focuses on the time constant $\tau_2$, which governs the gradual afterglow characteristics following the initial steep decay. This parameter is one of the most critical for disaster-response robots, which require visual tracking over extended periods. To stabilize parameter identification near the detection limit, where the effects of $C$ and $\mathrm{A}_2$ become similar, often leading to parameter coupling, the median value of the average illuminance during the final 10 s for all samples was fixed as a “common $C$.”

Figures 4(B) to 4(E) present the luminous decay curves for each powder content relative to irradiation time. Across all specimens, 0.5 s of irradiation results in insufficient excitation and rapid decay. However, decay characteristics significantly improve with 1.0 s of irradiation, and by 2.0 s, the specimens exhibit gradual decay behavior comparable with that under irradiation for 3.0 s or longer. These results indicate that a minimum of 2.0 s of irradiation is required to ensure afterglow persistence.

Conversely, extending irradiation to 60.0 s results in afterglow intensities equal to or lower than those at 30.0 s. In low-concentration specimens (3 and 5 g), $\tau_2$ decreases from 6.9 to 5.3 s and from 9.8 to 6.7 s, respectively. High-concentration specimens exhibit near-saturation behavior, with $\tau_2$ changing from 10.9 to 11.2 s (10 g) and from 11.7 to 13.7 s (20 g). These results indicate that excessive irradiation tends to accelerate afterglow decay, which is likely attributable to “photo-stimulated detrapping.”[28] Generally, while phosphorescent materials such as $SrAl_2O_4$: Eu, Dy are excited by specific wavelengths, excessive irradiation promotes the release of previously trapped carriers.[28] Consequently, the additional energy input no longer contributes to the accumulation of additional carriers, leading to a significant decrease in the incremental gain in afterglow intensity relative to the extended irradiation time. Given the limited improvement in $\tau_2$ between 10.0 and 30.0 s and the degradation at low concentrations, the incremental gain in stored energy per unit of irradiation time decreases significantly beyond 10.0 s. Therefore, regardless of powder content, an irradiation window of 2.0 to 10.0 s is the most reasonable in terms of both energy efficiency and emission persistence.

Within the optimal range of 2.0–10.0 s, the relationship between powder content and afterglow performance was assessed quantitatively. For each powder content, the representative time constant $\tau'_2$ was defined as the arithmetic mean of the $\tau_2$ values obtained across five different irradiation durations (2.0, 3.0, 4.0, 5.0, and 10.0 s). The calculated values were 6.475 s (3 g), 7.775 s (5 g), 10.025 s (10 g), and 12.8 s (20 g).

Based on these values, the incremental improvement in $\tau'_2$ per unit of powder content reaches a maximum of 0.650 s/g when increasing the content from 3 to 5 g. However, this enhancement efficiency, which represents the marginal gain in afterglow duration relative to the added powder mass, exhibits a downward trend at higher concentrations, dropping to 0.450 s/g (5–10 g range) and 0.278 s/g (10–20 g range).

## 2.6 Summary of Phosphorescent Material Design and Application to Soft Actuators

By integrating the results of the mechanical and optical property evaluations discussed above, we can determine the optimal mixing ratio for practical use in soft actuators. From a mechanical perspective, while no definitive trend was observed for powder contents up to 5 g, mechanical properties exhibited a downward trend in the range of 5–30 g, suggesting that an excessively high powder content becomes a factor that increases the risk of failure during large deformations. From an optical perspective, we clarified that excessive irradiation times lead to a decrease in luminous performance due to photo-stimulated detrapping. Consequently, an irradiation window of 2 to 10 s was identified as the optimal duration to maximize phosphorescent performance. When comparing the values of $\tau'_2$ for 3, 5, 10, and 20 g within this optimal irradiation range, the improvement efficiency per gram reached its maximum value of 0.650 s/g when increasing the content from 3 to 5 g. In the interval from 5 to 10 g, the improvement efficiency decreased to 0.450 s/g. This trend indicates that while the 10-g condition presents an increased mechanical risk compared with the 5-g condition, the rate of optical performance gain tends to decline. Therefore, according to our goal of realizing soft actuators using phosphorescent materials, actuators were fabricated with a phosphorescent powder content of 5 g. This condition maximizes phosphorescent performance while ensuring that the inherent mechanical properties of the base material are maintained.

# 3 Actuator Evaluation

To evaluate the luminous behavior and deformation characteristics of an actuator using the phosphorescent silicone material and to verify its practical visibility through long-distance UV irradiation tests, a bellows-type pneumatic actuator was prototyped using 5 g of Luminova powder per 50 g of Ecoflex 00-30. Performance was assessed through fundamental actuation experiments, measurements of expansion/contraction and internal pressure estimation in darkness, and evaluations of long-distance luminous performance and visibility using a UV laser pointer.

## 3.1 Actuation Experiments

### 3.1.1 Experimental Methods

To evaluate the expansion and contraction behavior of the prototyped bellows actuator, the internal pressure was incrementally varied from 0 to 2.0 kPa in steps of 0.1 kPa using the setup shown in Fig. 5(A). The axial length was measured at each pressure level (see Figs. 5(B) to 5(D)).

### 3.1.2 Experimental Results

The relationship between internal pressure and actuator length is presented in Fig. 5(E) (mean $\pm$ SD, n = 3). The actuator length increases monotonically with internal pressure, expanding from an initial 150 mm to approximately 230 mm at 2.0 kPa. To model this behavior, the following second-order polynomial was derived using the least-squares method (Fig. 5(F)):

$$L = 16.4P^2 + 1.21P + 153. \tag{3}$$

This model exhibits a high coefficient of determination ($R^2 = 0.977$), demonstrating a strong correlation between the experimental values and the approximation.

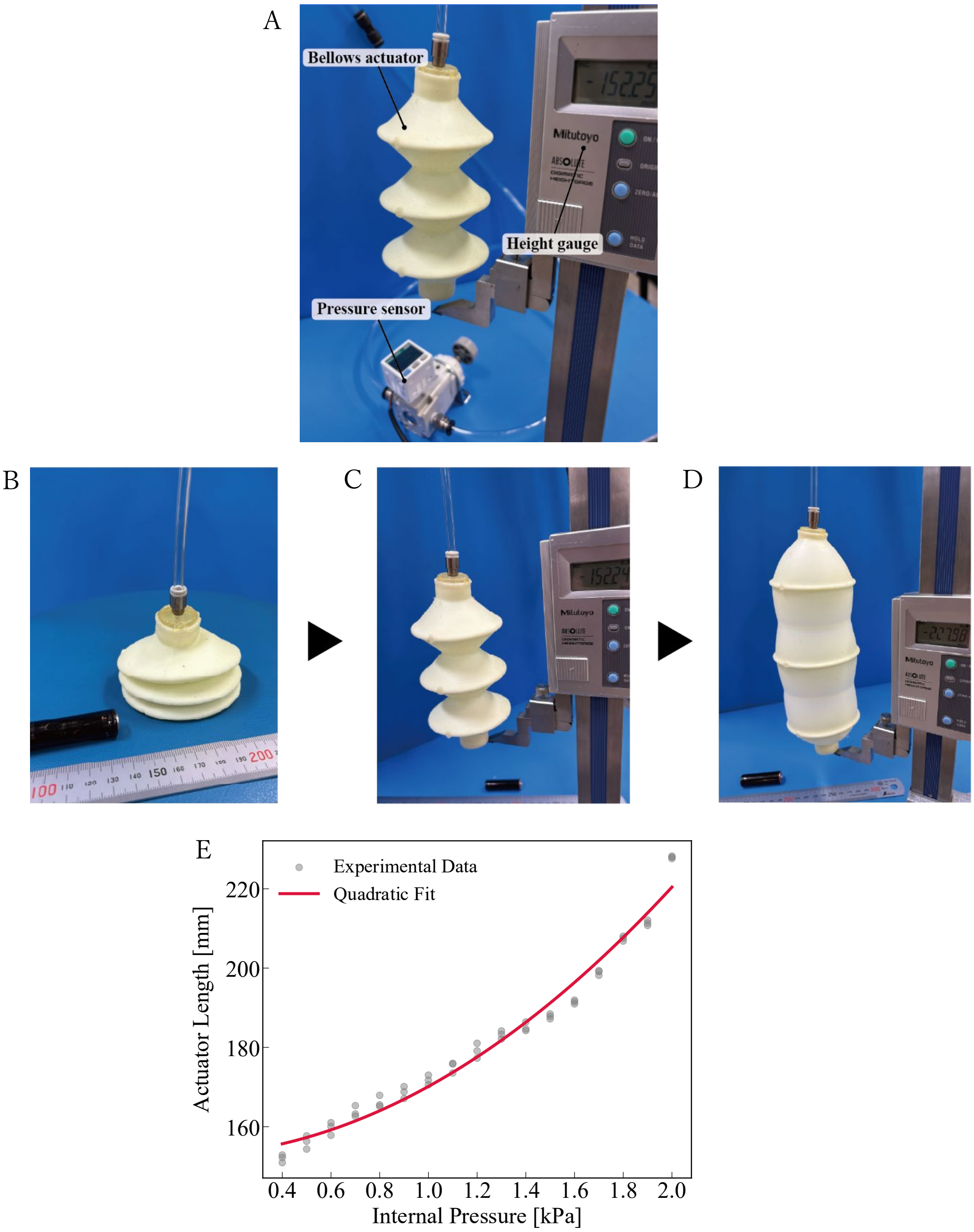

FIG. 5. Evaluation of actuation characteristics of a bellow-type pneumatic actuator. (A) Experimental setup for measuring the axial displacement of the actuator. A height gauge and pressure sensor are used to precisely measure the actuator length relative to the internal pressure. (B–D) Deformation behavior under various pressure conditions: (B) 0 kPa (unpressurized), (C) 0.4 kPa (reference length), and (D) 2.0 kPa (maximum pressure). The structure of the axial extension of the bellows is observed as the internal pressure increases. (E) Relationship between internal pressure and actuator length. The graph displays all measured values from three trials (Experimental Data) and a quadratic approximation model (solid line) identified using the least-squares method. The actuator extended from an initial length of 150 mm to a maximum of approximately 230 mm. The model shows high goodness-of-fit with a coefficient of determination $R^2 = 0.977$ ·

## 3.2 Measurement of Expansion and Contraction in Darkness and Estimation of Internal Pressure Applied to the Actuator

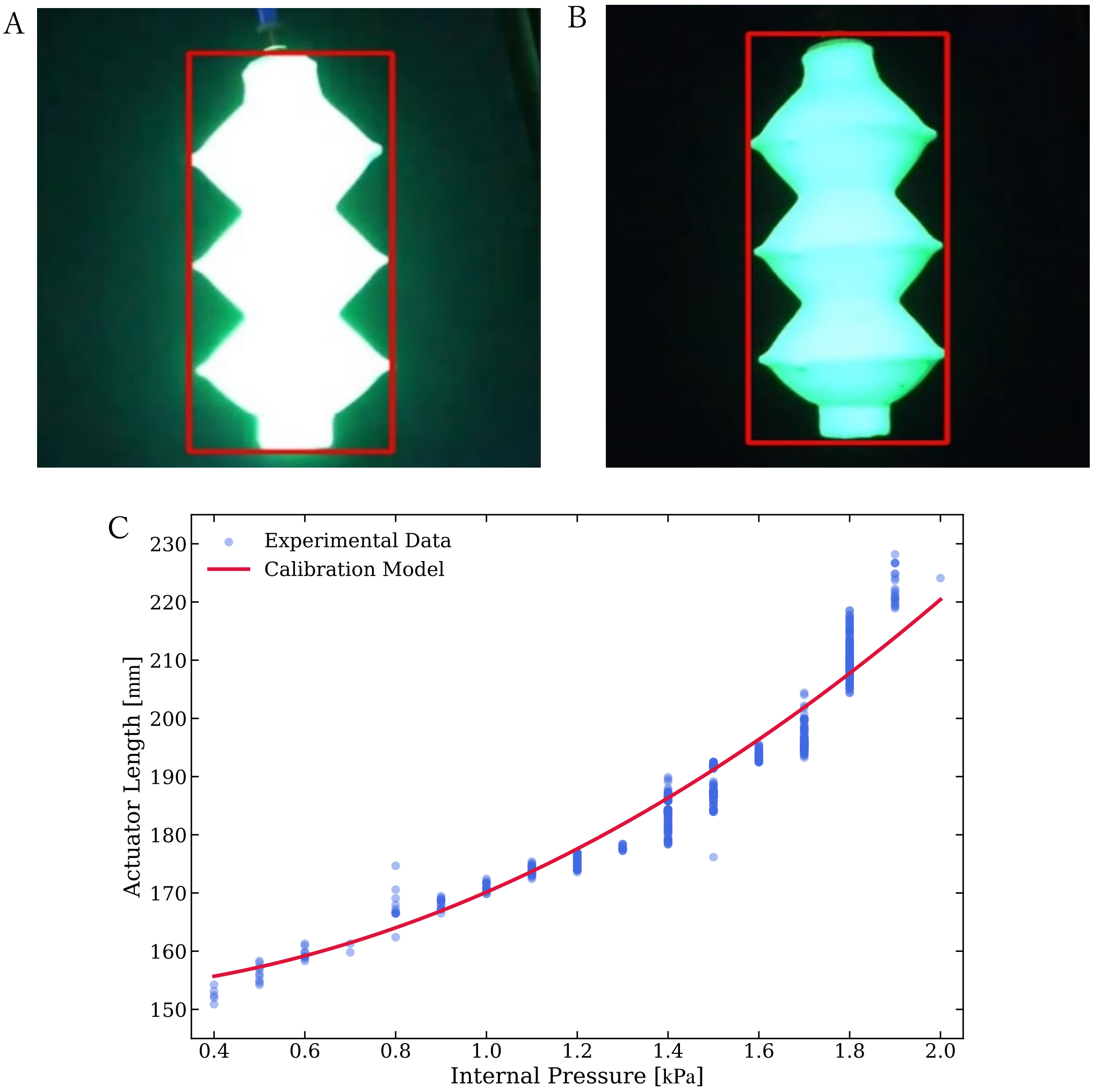

FIG. 6. Image analysis and internal- pressure estimation of the actuator using passive luminescence. (A, B) Region extraction of the actuator in dark conditions. By dynamically switching the processing logic based on changes in ambient illuminance, stable contour extraction is achieved under both (A) UV irradiation and (B) passive-luminous conditions. (C) Relationship between internal pressure and actuator length calculated via image analysis. The measured data (blue dots) show excellent agreement with the calibration model (red line), enabling internal- pressure estimation with high accuracy (RMSE = $8.88 \times 10^{-2}$ kPa).

### 3.2.1 Experimental Methods

We performed axial length measurements and estimated the internal pressure of the phosphorescent actuator in a dark environment using a model based on Equation (3). The internal pressure was continuously varied from 0 to 2.0 kPa, with behaviors recorded using a camera and pressure sensor. This procedure involved repeated cycles, each consisting of 30 s of UV irradiation, followed by a 2-min driving phase in the phosphorescent state.

To extract deformation behavior under varying lighting conditions, the captured video was analyzed by dynamically switching the image processing logic between the UV-irradiated and phosphorescent states. Algorithm selection was automated based on the average frame luminance to account for the significantly different contrast environments in the UV-on and UV-off states. During UV irradiation, G-channel extraction combined with threshold-based binarization was employed to suppress optical noise from reflections and background light. In contrast, for the phosphorescent (UV-off) state, HSV-based hue specification was utilized to ensure stable region extraction under low-light conditions. Internal pressure and length were measured synchronously with a temporal resolution of less than $3.33 \times 10^{-2}$ s. Pixel counts were then converted into physical axial length (mm) using the reference length of 152 mm (at 0.4 kPa) from the calibration as a baseline.

### 3.2.2 Experimental Results

Figures 6(A) and 6(B) illustrate the image analysis process during actuation in darkness, showing the extraction of the actuator length under UV irradiation and via passive luminescence, respectively. The relationship between measured internal pressure P and length L derived from image analysis is presented in Fig. 6(C). The measured data (blue dots) align well with the calibration curve (red line). The root-mean-squared error (RMSE) between the measured and estimated internal pressure is $8.88 \times 10^{-2}$ kPa.

## 3.3 Evaluation of Long-Distance Luminous Performance and Visibility Using a UV Laser Pointer

### 3.3.1 Experimental Methods

To evaluate excitation and visibility from a long distance, a handheld UV laser pointer (405 nm, 5 mW) was used to irradiate the actuator from a distance of 120 m in a dark environment. As illustrated in Fig. 7(A), we recorded the deformation behavior through close-up photography and conducted visibility tests from the observation point using a standard digital camera (iPhone 15, Apple Inc.).

### 3.3.2 Experimental Results

The deformation behavior before and after UV excitation was recorded via close-up photography. While the actuator operated without luminescence before irradiation, it maintained bright phosphorescent emission after excitation (Figs. 7(D) and 7(E)). Figures 7(F) to 7(H) present the results of the visibility test recorded from the observation point. While the actuator was invisible prior to irradiation, it became clearly visible during the irradiation process and continued to emit a strong afterglow after irradiation ended. These results demonstrate that phosphorescent emission can be clearly visualized from 120 m without high-sensitivity equipment.

# 4 Discussion

## 4.1 Efficacy of the State-Estimation Model Using Passive Luminescence

Actuator length was successfully measured via image analysis in both the fluorescent and subsequent phosphorescent states, suggesting that our contour extraction method is applicable to various similar soft robotic systems. Notably, the RMSE between the estimated and actual internal pressures was $8.88 \times 10^{-2}$ kPa, which is comparable to the 0.1 kPa resolution of the measurement system. These findings demonstrate our model’s effectiveness for identifying internal pressure from 0.4 to 2.0 kPa in dark environments.

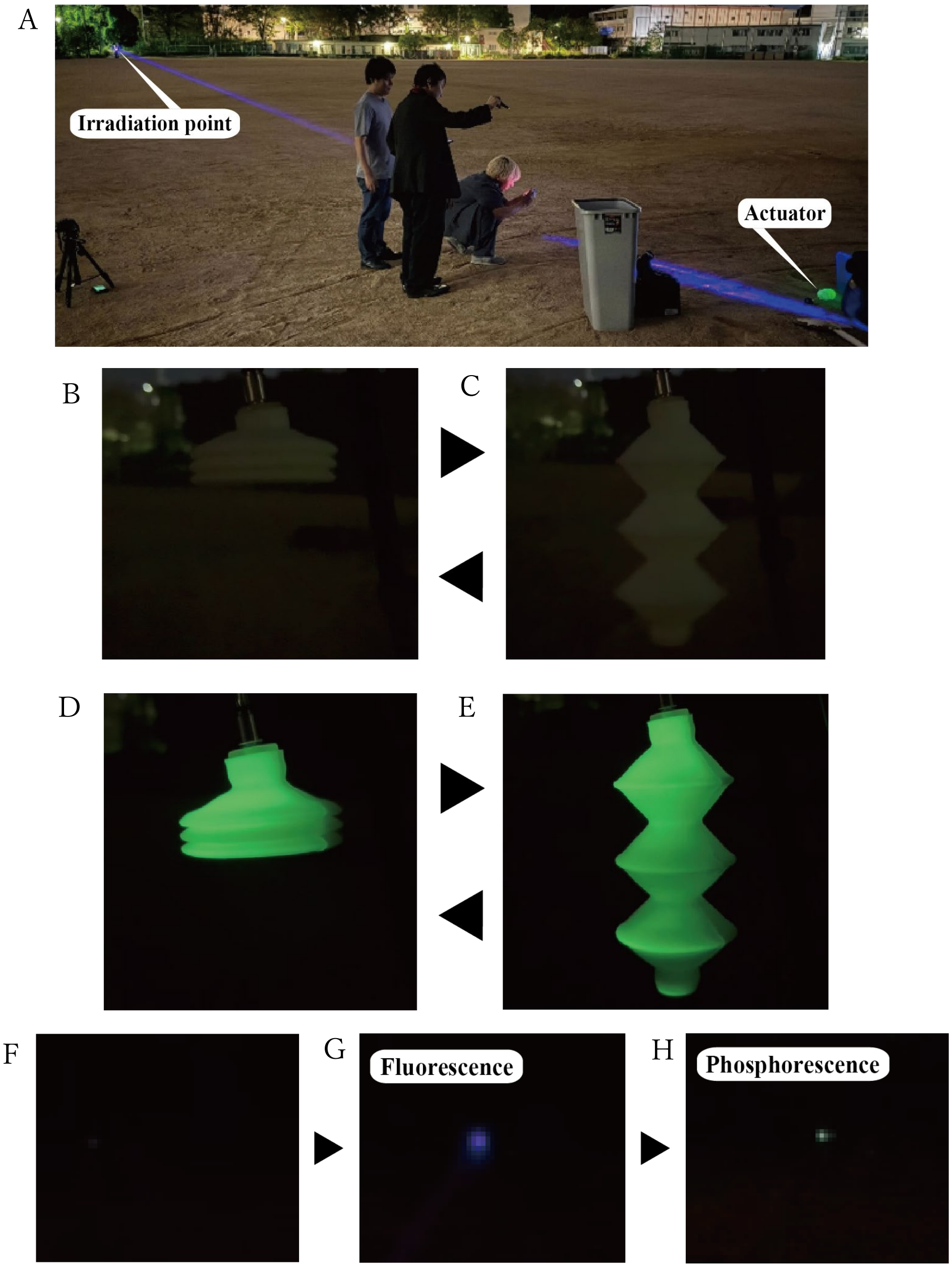

FIG. 7. Visibility evaluation via remote excitation at a distance of 120 m. (A) Setup for the long-distance excitation experiment. The actuator was excited from a distance of 120 m using a 5 mW UV laser pointer. (B–E) Close-up comparison of the actuator's deformation behavior before and after UV excitation. Before irradiation (B, C), the actuator is nearly invisible; however, after irradiation (D, E), it exhibits intense phosphorescence in both contracted and expanded states, maintaining high visibility. (F–H) Observation from the 120 m viewpoint. While the actuator is completely invisible before irradiation (F), its position becomes vividly identifiable through passive luminescence after irradiation (H), following the excitation phase (G). These results demonstrate that the robot's state can be identified from long distances without the need for specialized high-sensitivity cameras.

Furthermore, this method holds potential beyond internal state monitoring, serving as a sensing technology for measuring interactions with the external environment. For example, by maintaining a constant internal pressure and capturing changes in length based on passive luminescence, it is possible to estimate external pressures or contact loads. By enabling the remote sensing of a robot’s deformation using only visual information, eliminating the need for onboard power and electronic communication, this technology supports battery-free, long-distance state monitoring in dark environments, serving as a foundational tool for the assessment of a robot’s internal state and its surrounding environment in obstacle-laden disaster sites.

## 4.2 Visibility in Real-World Environments and Operational Safety

Visibility tests confirmed that passive luminescence can be excited and visualized from a long distance in real-world environments. For disaster-relief applications, we discuss the human safety of the Class-3R laser pointer used in our experiments. According to ANSI Z136.1, the maximum permissible exposure is approximately 2.5 $mW/cm^2$, assuming a 0.25 s blink reflex.[29] The laser exposure E is expressed as

$$E = \frac{P}{\pi(D/2)^2}, \tag{4}$$

where P is the output [mW], and D is the diameter of the laser beam. Based on Equation (4), a beam diameter $D \approx 1.6$ cm is required to satisfy $E \leqq 25$ $W/m^2$. Because the laser pointer used in this study has a beam diameter of 1.6 cm or larger at a distance of 5 m, it can be used safely if irradiation is performed from a distance of at least 5 m.[30,31] For searches at closer ranges, the use of a lower-output Class-2 laser is recommended. Even with lower output, the shorter irradiation distance would sufficiently excite the actuator used in this study. These results indicate that the fabricated material can be easily excited by long-distance light irradiation, achieving safe and stable visibility in real-world environments such as disaster sites.

# 5 Conclusions

In this study, we developed a passive-luminescence soft actuator by evaluating phosphorescent silicone materials to enhance robot visibility in low-light environments. Characterization experiments revealed a tradeoff in which increasing powder content improves luminance but reduces extensibility and toughness. We confirmed that stable phosphorescence could be achieved with only a few seconds of UV irradiation. The proposed bellows-type pneumatic actuator exhibited a clear relationship between internal pressure and axial extension. We demonstrated that actuator length could be measured using an external camera, even in low-light environments, enabling the estimation of internal pressure. Furthermore, the actuator remained visible from 120 m under dark conditions. The safety of laser irradiation for human exposure was discussed based on safety standards, indicating that the device can be used safely from a distance of at least 5 m.

These results demonstrate that the proposed actuator provides a practical means of enhancing soft robot visibility in disaster sites. Beyond search and rescue, this methodology offers significant potential for biomedical applications. For example, integrating biodegradable phosphorescent polymers could enable the non-invasive, long-term monitoring of implantable soft devices as they degrade within the body, eliminating the need for internal power sources. Future work will include excitation tests using safer Class-1 or Class-2 light sources and evaluations under wet or rainy conditions.

## Acknowledgments

This work was supported by JST Moonshot R&D Program Grant Number JPMJMS2034. We would like to thank Editage (www.editage.jp) for English language editing.

## Author contributions

Naoto Kikuta conducted the experiments, analyzed the data, and wrote the manuscript. Shota Miyake contributed to the experimental design and technical discussions. Takumi Hatano assisted with the experiments and material preparation. Kazuki Abe and Masahiro Watanabe contributed to the technical discussions. Kenjiro Tadakuma supervised the research and reviewed the manuscript. All authors approved the final manuscript.

## Statements and declarations

Ethical considerations

Not applicable.

Consent to participate

Not applicable.

Consent for publication

Not applicable.

Declaration of conflicting interest

The author(s) declared no potential conflicts of interest with respect to the research, authorship, and/or publication of this article.

Funding statement

This work was supported by JST Moonshot R&D Program Grant Number JPMJMS2034.

Data availability

The datasets generated and/or analyzed during the current study are available from the corresponding author upon reasonable request.

## References

1. Murphy RR. Trial by fire: rescue robots. IEEE Robot Autom Mag 2004;11(3):50-61.
2. Matsuno F, Tadokoro S. Rescue robots and systems in Japan. In: Proceedings of the IEEE International Conference on Robotics and Automation. New Orleans, LA. IEEE: New York, 2004; pp. 12-20. doi: 10.1109/ROBIO.2004.1521744.
3. Chiu Y, Shiroma N, Igarashi N, et al. FUMA: environment information gathering wheeled rescue robot with one-dof arm. In: Proceedings of the IEEE International Workshop on Safety, Security, and Rescue Robotics (SSRR).

Kobe, Japan, 2005; pp. 81-86.

4. Klamt T, Rodriguez D, Schwarz M, et al. Supervised autonomous locomotion and manipulation for disaster response with a centaur-like robot. In: Proceedings of the IEEE/RSJ International Conference on Intelligent Robots and Systems (IROS). Madrid, Spain. IEEE: New York, 2018; pp. 1-8. doi: 10.1109/IROS.2018.8594509.

5. Even S, Ozkan-Aydin Y. Locomotion and obstacle avoidance of a worm-like soft robot. In: Proceedings of the IEEE/RSJ International Conference on Intelligent Robots and Systems (IROS). Detroit, MI, 2023; pp. 6491-6496.

6. Cheah W, Groves K, Martin H, et al. MIRRAX: A reconfigurable robot for limited access environments. IEEE Trans Robot 2023;39(2):1341-1352. doi: 10.1109/TRO.2022.3207095.

7. Li C, He Q, Wang Y, et al. Highly robust and soft biohybrid mechanoluminescence for optical signaling and illumination. Nat Commun 2022;13(1):3914. doi: 10.1038/s41467-022-31705-6.

8. Zhou J, Wang B, Du X, et al. Soft devices empowered by mechanoluminescent materials. Adv Mater 2023;35(31):2301824.

9. Onodera M, Tani A, Takemoto Y. Clothing Design Using High-Visibility Materials to Support Rapid Response in Emergencies;41. J Cloth Hyg Division Bull; pp. 2-7, 2022.

10. Fu X, Wan G, Guo H, et al. Self-healing actuatable electroluminescent fibres. Nat Commun 2024;15(1):10498. doi: 10.1038/s41467-024-53955-2.

11. Uesugi T, Isayama K, Shintake S. A biohybrid soft robot powered by desiccated Lampyridae (firefly) lantern muscles. In: Proceedings of the IEEE/RSJ International Conference on Intelligent Robots and Systems (IROS). Las Vegas, NV, 2020; pp. 10255-10260.

12. Yu J, Wang B, Du X, et al. Fluorescent magnetic spores for three-dimensional tracking of microrobots. IEEE Trans Robot 2019;35(6):1353-1368.

13. Yen WM, Weber MJ. Inorganic Phosphors: Compositions, Preparation and Optical Properties. CRC Press, 2004.

14. Lakowicz JR. Principles of Fluorescence Spectroscopy. 3rd edn. Springer, 2006.

15. Blasse G, Grabmaier BC. Luminescent Materials. Springer. doi: 10.1007/978-3-642-79017-1, 1994.

16. Zhang Y, Zhao J, Cui X, et al. Super elastic and negative triboelectric polymer matrix for high performance mechanoluminescent platforms. Adv Funct Mater 2023;33(25):2108672.

17. Rosset S, Shea HR. Flexible and stretchable electrodes for dielectric elastomer actuators. Appl Phys A 2013;110(2):281-307. doi: 10.1007/s00339-012-7402-8.

18. Vos JJ. Twenty-five years of photopic and scotopic photometry. Color Res Appl 2006;31(4):320-335.

19. Li C, Yang G-Z, Bellingham J, et al. Flexible mechanoluminescent SrAl2O4:Eu film with tracking capability. Adv Mater Technol 2022;7(10):2200356.

20. Japanese Industrial Standards Committee. JIS;K 6251:2022 Rubber, Vulcanized or Thermoplastic — Determination of Tensile Stress–Strain Properties. Japanese Standards Association; 2022.

21. Ahmed S, Jones FR. A review of particulate reinforcement theories for polymer composites. J Mater Sci 1990;25(12):4933-4942. doi: 10.1007/BF00580110.

22. Fu SY, Feng XQ, Lauke B, et al. Effects of particle size, particle/matrix interface adhesion and particle loading on

mechanical properties of particulate–polymer composites. Compos B Eng 2008;39(6):933-961. doi: 10.1016/j.compositesb.2008.01.002.

23. Flandin L, Brechet Y, Canova R, et al. Interfacial phenomena in filler-reinforced elastomers. Polymer 2001;42(19):8273-8280.
24. Busfield JJC, Liang H, Fukahori Y, et al. The influence of filler shape on the stiffness of filled rubbers. Rubber Chem Technol 2005;78(2):243-257.
25. Hölsä J. Persistent luminescence beats the afterglow: 400 years of persistent luminescence. Electrochem Soc Interface 2009;18(4):42-45. doi: 10.1149/2.F06094IF.
26. Van den Eeckhout K, Poelman D, Smet PF. Markers and mapping: the real potential of persistent luminescence. Light Sci Appl 2013;2:e82.
27. Tu D, Xu C, Yoshida A, et al. Probing the trap distribution in SrAl2O4:Eu2+,Dy3+ by thermally stimulated luminescence. Appl Phys Lett 2016;109(13):131901.
28. Vitola V, Ritums A, Lagovics R, et al. The phenomena of photo-stimulated detrapping in SrAl2O4:Eu,Dy. J Lumin 2019;212:234-239.
29. Rockwell RJ Jr, Ertle WJ, Moss CE. Safety Recommendations of Laser Pointers. Rockwell Laser Industries, Inc., 2009.
30. International Commission on Non-Ionizing Radiation Protection (ICNIRP). ICNIRP Guidelines on Limits of Exposure to Laser Radiation of Wavelengths between 180 nm and 1,000 μm. Health Phys 2013;105(3):271-295. doi: 10.1097/HP.0b013e3182983fd4.
31. International Electrotechnical Commission (IEC). IEC 60825-1: Safety of Laser Products—Part 1. edn 3.0, 2014.